# Artificial Intelligence and Machine Learning in Emergency Evacuation Systems: State-of-Art, Challenges and Opportunities

**Fahmina Binte Ibrahim[1], Tanzim Hayat[2], and Sadia Islam Ritu[3]**

[1]Department of Geography and Environmental Studies, Texas State University, San Marcos, TX, USA
[2]Department of Disaster Science and Climate Resilience, University of Dhaka, Dhaka, Bangladesh
[3]Department of Geography and Environmental Studies, Texas State University, San Marcos, TX, USA

*Abstract*— **Emergency evacuations are increasingly difficult to manage due to dynamic hazards, dense urban transportation networks, and complex human behavior, which limit the effectiveness of traditional static evacuation plans. Rapid changes in road conditions, congestion, and population movement require evacuation strategies that can adapt in real time. This review examines recent research on artificial intelligence and machine learning for emergency evacuation and transportation management, with a focus on data-driven approaches that support dynamic routing, congestion mitigation, and operational decision support. The paper synthesizes work across building, urban, and regional evacuation contexts, highlighting how intelligent systems combine transportation networks, sensor data, and human mobility information to improve evacuation efficiency and safety. The review also discusses key challenges that affect real-world deployment, including limited operational validation, data availability and privacy concerns, interoperability across transportation and emergency systems, and issues related to human trust and compliance. By consolidating current knowledge and identifying critical gaps, this work provides practical insights for advancing intelligent transportation systems that support safer, more responsive, and more reliable evacuation planning and operations.**

## I. INTRODUCTION

Today’s emergency evacuation processes involve navigating through complex configurations of crowded urban zones, expansive public venues, and advanced smart structures. Conventional evacuation strategies often rely on fixed routes and human decision-making, which may prove ineffective when unforeseen emergencies occur [1]. From natural disasters to fires in buildings to security incidents, conditions can rapidly change, rendering static plans obsolete [2]. Managing evacuations effectively involves rapid adaptation and real-time route adjustments, along with prioritizing resource allocation in situations where time is critically limited [3]. The use of Artificial Intelligence (AI) and Machine Learning (ML) promises to revolutionize evacuation management by shifting from reactive responses to proactive planning [4]–[6]. AI-driven evacuation systems can fulfill the high standards of safety-critical emergencies by applying real-time processing of large amounts of sensor and crowd data, learning from past events, and making decisions in complex situations [7], [8].

AI and machine learning techniques have been employed in a range of evacuation scenarios. For example, by leveraging data from previous incidents and simulations, machine learning can predict evacuation schedules, crowd movement behaviors, and risk levels [9]. Using reinforcement learning, agents can create adaptive evacuation approaches in complicated scenarios, including guiding people around hazards or reducing bottlenecks across multiple floors of buildings [9], [10]. The field of computer vision within AI monitors crowds continuously, assessing their density and motion to spot signs of congestion or panic immediately with high accuracy [11], [12]. These capabilities allow the evacuation system to continuously update directions to evacuees and emergency personnel as the crisis progresses.

The integration of artificial intelligence for evacuation decision support into city and building infrastructure has been launched. At the pilot level, smart buildings are equipped with IoT sensors for occupancy, smoke, etc., connectivity, and AI-based controllers to detect emergencies and recalculate routes in less than a second [13]. Some early results indicate fine improvements, such as in the case of a large smart building deployment where evacuations were 30 to 40 percent faster as compared to traditional alarm-and-exit systems [13]. The investigation is motivated by the rapid growth of research on AI-enabled evacuation solutions and the need to synthesize existing knowledge. Despite many promising results across different domains, a clear understanding is still lacking regarding which AI and machine learning techniques are most effective in specific contexts, the magnitude of achievable performance improvements, and the key challenges that must be addressed for successful real-world deployment [7], [14].

This article provides a comprehensive perspective on the role of artificial intelligence and machine learning in emergency evacuation systems, focusing on how intelligent, data-driven approaches can support adaptive evacuation decision-making under dynamic and uncertain conditions. Evacuation is treated not as a static routing problem, but as a complex, time-critical process shaped by evolving hazards, infrastructure constraints, and human behavior. By emphasizing these characteristics, the paper highlights how AI-enabled evacuation systems can enhance situational awareness, responsiveness, and coordination during emergencies, while also addressing the challenges associated with their practical implementation.

Through this perspective, the paper underscores that the effectiveness of AI-driven evacuation systems depends not only on algorithmic capability, but also on their ability to operate reliably within real-world emergency contexts. Issues such as system trust, human compliance, data availability, interoperability, and regulatory feasibility remain central to the successful adoption of intelligent evacuation technologies. By articulating these cross-cutting challenges and opportunities, this work establishes a coherent foundation for understanding how AI-based evacuation systems can evolve toward safe, trustworthy, and operationally viable components of modern emergency management.

## II. Categorization Of Artificial Intelligence And Machine Learning Approaches In Evacuation Study

The existing studies on smart evacuation systems can be classified into six primary methodological groups: 1) supervised learning, 2) reinforcement learning, 3) computer vision combined with deep learning, 4) hybrid simulation and optimization techniques,5) evolutionary algorithms along with metaheuristics, and 6) multi-model data fusion approaches [14]–[17]. Each category addresses different aspects of the evacuation challenge.

**Supervised learning (SL)**: These approaches use historical data or simulation-generated data to train models that predict events like evacuation durations or crowd movements [18], [19]. Algorithms such as regression models and classification trees are commonly employed. For example, XGBoost ensemble models have demonstrated excellent accuracy in forecasting building evacuation durations, with an $R^2$ value around 0.94 and an average error of approximately 36 seconds [11]. The strength of supervised learning algorithms is their speed and interpretability; after training, they can deliver nearly instant forecast and offer uncertainty estimates to support decisions [20], [21]. However, they require a large amount of labeled data and often fail to perform well outside the specific conditions of their training set [22].

**Reinforcement learning (RL):** Reinforcement learning techniques focus on developing an evacuation strategy within a simulated or game like environment, where each interaction with the environment relies on trial and error to improve the policy [6]. Modern deep reinforcement learning algorithms (e.g. Deep Q-Networks and Proximal Policy Optimization) allow the agents to cope with complex and dynamic situations with multiple moving evacuees and hazards [23], [24]. Reinforcement learning has demonstrated the ability to identify improved evacuation methods that can surpass traditional approaches. For example, a research application of deep reinforcement learning with a particle dynamics environment to the emergency evacuation of a room with obstacles has reported that the deep-RL agent based on Dyna-Q successfully navigated a room filled with concave obstacles where the traditional self-driven-force models could not even fully evacuate and hence demonstrated that RL found a policy which was outside the prediction of human intuition [10]. A significant challenge in Reinforcement Learning is the requirement of huge training process, as these systems often need to simulate millions of evacuation scenarios to determine the most effective strategies [10]. Training the model requires significant computational resources and the strategies learned can sometimes be complex and opaque, like a 'black box' [6]. However, once trained, the RL policy can make quick decisions in just a few seconds [23].

**Computer vision and deep learning (CV & DL):** Computer vision methods, usually involving deep neural networks, are used to analyze the live video feed of the crowd during an evacuation [25]. The vision-based systems monitor and provide situational awareness to evacuation managers by analyzing features such as crowd density, rate of flow, and identifying signs of panic or congestion [26], [27]. For example, convolutional neural network-based approaches have demonstrated nearly 97% classification accuracy in estimating [28], [29]. Such systems operate at sub-second inference speeds, making them suitable for real-time monitoring [30]. The rich, detailed data (e.g. identifying where bottlenecks form) allows proactive interventions [31], [32]. There are some limitations, such as the need for extensive computing power for handling numerous camera streams and the impact of environmental conditions like bad lighting or smoke, which can degrade precision [33]–[35].

**Simulation-optimization hybrid (SO)**: An innovative strategy merges physics-based simulations with AI-powered optimization loop [36], [37]. In this idea, simulation models such as detailed crowd movement or fire spread simulations are used to evaluate potential evacuation strategies, with an optimization algorithm, whether machine learning-based or heuristic, gradually refining those [36], [38]. This integration combines the authenticity of simulated environments with the rapid processing capabilities of AI. Researchers have demonstrated simulation optimization systems that keep the computational cost steady despite growing scenario sizes by effectively narrowing down the search for optimal routes [36]. In practice, such systems can generate evacuation direction in real time for huge crowds, unlike traditional optimization techniques that find it difficult due to the state-space explosion [39], [40]. Although the simulation-based approach has a high level of realism, the degree of accuracy will vary according to the fidelity of the underlying model, while behavioral and physical parameters require precise calibration to generate reliable evacuation predictions [41], [42].

**Evolutionary algorithms and metaheuristics (EA/MH):** Several studies apply genetic algorithms, particle swarm optimization, and similar metaheuristic techniques to evacuation planning [43]–[46]. These algorithms explore an array of possible evacuation routes or evacuation-time schedules and refine those toward better solutions according to fitness criteria such as minimizing egress time or maximizing path robustness. They serve as valuable tools in multi-objective optimization scenarios with uncertainty, helping to determine paths that are efficient and robust in environments with possible obstacles [47]–[49]. Several studies utilizing evolutionary or meta-heuristic optimization techniques have reported better evacuation performance in terms of travel time or the number of evacuees accommodated than static solutions under uncertainty such as travel demand variations and road segment disruptions [50]–[52]. They are processing-intensive (running for minutes) and need careful parameter tuning, so consequently they are often used in offline planning or early in the design and not necessarily in a live guidance scenario.

**Multi-modal data fusion systems (MMDFS)**: State-of-the-art evacuation technologies combine information from multiple channels like sensors within buildings, surveillance footage, social media platforms, meteorological data, and hazard forecasts to develop the most complete understanding of an ongoing crisis [53]. AI techniques are then used to fuse these data and make decisions [54], [55] . Multi-modal systems have an advantage in being robust against failures in individual data sources and in handling complex decision-making (e.g., considering both physical damage and crowd panic) [56], [57]. However, incorporating numerous subsystems increases the overall complexity of the system and the likelihood of potential failure modes [58].

TABLE I
AI- AND MACHINE LEARNING–BASED EVACUATION STUDIES

| Author | Type | Methods | Data/ Context | Application | Key Findings |
| --- | --- | --- | --- | --- | --- |
| [59] | SL | Interpretable ML (Elastic-Net LR + SHAP) | Post-hurricane household survey data | Predicting hurricane evacuation decisions | Outperformed traditional linear models in fit and predictive accuracy for evacuation decision |
| [60] | SL | Semi-supervised neural network metamodel (self-training on simulator data) | Simulated fire scenarios in a nuclear power plant | Estimating evacuation time during nuclear plant fire emergencies | Accurately predicted evacuation time with limited labeled data, effectively matching fire simulation outcomes |
| [61] | RL | Multi-Agent RL (Q-learning agents with/without collaboration) | Simulated dynamic environment (incl. airport evacuation scenario) | Coordinating robotic agents to explore and evacuate under emergencies | Collaborative multi-agent RL reduced evacuation time and casualties compared to single-agent approaches under both static and dynamic threats |
| [62] | RL | Deep Q-Network (DQN) for real-time route guidance (with comparisons to PPO) | Building fire simulation (indoor sensors, spreading fire) | Dynamic evacuation route guidance in smart buildings | RL-based dynamic evacuation strategy slightly outperformed static plan, evacuating ~1–2% more people faster than the across fire scenarios. |
| [63] | CV & DL | Vision-based crowd density estimation (YOLOv3 detector + density heatmaps) with pedestrian tracking; integrated Cellular Automata simulator | Video imagery of crowded public spaces (66k+ images for model training) | Preventing stampedes via crowd monitoring and evacuation simulation | Achieved 96.5% real-time crowd detection accuracy with ~0.177 m positioning error |
| [64] | CV & DL | Multi-camera surveillance network with DL for detection, tracking, and person Re-ID (explainable attention-based model) | Smart building digital twin (multiple CCTV cameras) | Continuous evacuee tracking in building fires for situational awareness | Developed an automated, real-time evacuee tracking system across cameras, enhancing intelligent evacuation management (digital twin) |
| [65] | SO | Monte Carlo crowd simulation for congestion prediction + dynamic route updates (iterative re-planning) | Complex building layouts (e.g. hospitals, offices) | Adaptive evacuation guidance (smart signage that updates in real time) | ~21% reduction in average evacuation time versus a static exit-sign strategy, by preemptively rerouting occupants away from predicted chokepoints |
| [66] | SO | MIP-LNS-SIM framework (Mixed-Integer Programming + Large-Neighborhood Search + Agent-Based Simulation) | Harris County, Texas evacuation road network; simulation-based congestion-dependent delays | Large-scale evacuation planning under realistic traffic and congestion | Simulation-assisted optimization significantly improved evacuation clearance times; producing more robust, feasible, & efficient evacuation plans than optimization-only approaches |
| [67] | EA/MH | Hybrid nature-inspired metaheuristic (Emperor Penguin Colony algorithm enhanced PSO) | IoT-sensor-enabled smart building (fire emergency scenario | Optimal evacuation routing (fast, energy-efficient paths in building fire) | Achieved notable performance gains over baseline algorithms – 10.4% faster execution, 25% cost reduction, and ~11.9% lower energy use for evacuation route planning. |
| [68] | EA/MH | Bi-level optimization: Genetic Algorithm finds staged evacuation schedule, evaluated via Social Force Model simulation | Large indoor facility under fire threat (with potential congestion | Staged evacuation scheduling in building fire emergencies | Optimized phased evacuation drastically reduced crowd congestion while minimizing total evacuation time and occupants’ fire exposure risk compared to unguided evacuation. |
| [69] | MMDFS | Context-aware recommender fusing multi-source models (real-time IoT sensor data on hazards + crowd congestion model) | Sensor-equipped smart building (fire evacuation scenario) | Decision support system guiding occupants via best routes in real time | Simulation tests showed improved evacuees’ behavior predictability and responsiveness, enabling faster to and more efficient evacuations (reduced delays and safer egress) |
| [70] | MMDFS | Composite AI model (“GreyGNN-MARL”): Graph Neural Network for spatial modeling + Grey Wolf Optimizer + multi-agent deep RL | Wildfire evacuation in open terrain (dynamic grassland fire spread) | Dynamic route optimization under evolving disaster conditions | The integrated model outperformed traditional evacuation planning, improving evacuation time, route safety and success rates (avoiding hazards) in dynamic fire scenarios |

## III. Performance outcomes

Performance assessments across recent AI-based evacuation studies consistently demonstrate that machine-learning, reinforcement-learning, and optimization frameworks outperform traditional static routing on key metrics such as total evacuation time, clearance rate, and congestion reduction [61]–[64], [70]. Deep reinforcement learning has been shown to reduce congestion and lower the number of stranded evacuees by learning dynamic, adaptive routing strategies [71], [72]. For example, [71] demonstrated that a DRL agent can continuously update pedestrian paths to minimize travel time under changing conditions, while [72] demonstrated that their Reinforce Routing model achieves higher safety scores than classical methods by accurately adapting to flooded roads, traffic disruptions, and other real-time hazards. Evolutionary and metaheuristic algorithms—such as genetic algorithms and particle swarm optimization, have been shown to substantially reduce evacuation time compared with simple heuristic baselines; for example, the GLPSO method evacuated all 780 agents from a multi-room, multi-floor building in 170 s versus 229 s for a standard PSO model (≈26% reduction in total evacuation time), and multi-objective evolutionary approaches similarly report shorter total evacuation times than non-optimized evacuation plans [73]. Computer-vision-based crowd monitoring systems have demonstrated high accuracy in density estimation and hazard detection; for instance, one system achieved 95.3% detection accuracy with 7.4 MAE in crowd-counting from live video streams [74]. A major limitation is the validation gap, as many RL and simulation-optimization models are tested only in simulated environments due to the danger of real-world experimentation [10]. Researchers are addressing these issues through distributed computing and by focusing on edge computing near data sources. Scalability also varies, simulation-optimization frameworks generally scale efficiently to large populations, whereas deep RL models often require heavy computation when the number of agents grows [75], [76].

## IV. Challenges

Despite the promising progress, significant challenges remain before AI-driven evacuation systems can be widely adopted as reliable, standard tools in emergency management. We identify several key categories of challenges, as reported in the literature and evidenced by real-world:

**Validation and Trust:** A validation gap is one of the most frequently cited issues. Most RL and simulation-optimization studies are evaluated purely in simulated or virtual environments, with only a small minority incorporating data from real evacuations or drills, and even fewer reporting any operational deployment or field trials [77], [78]. This lack of real-world validation makes it hard for authorities to trust AI systems with life-critical decisions, given that many models remain confined to simulated testbeds and very few undergo full trials or operational deployments [79]. Stakeholders are hesitant to rely on unproven AI during crises; as several studies point out, building trust will require more pilot programs and controlled drills in which AI recommendations can be compared against human decisions under realistic conditions [80]. Until a body of evidence from real incidents or extensive drills accumulates, emergency managers may be reluctant to fully embrace autonomous evacuation guidance.

**Data Scarcity and Privacy:** Developing AI models for evacuation faces major data challenges. Large-scale emergencies are rare, leaving little real evacuation data, and human behavior under true stress is difficult to capture simulations can only approximate reality [81], [82]. Ethical and legal rules also restrict what data can be gathered. Continuously observing people through cameras or mobile devices raises significant privacy issues and following individuals’ movements during an emergency can violate privacy regulations even though such information might enhance safety [83]. While approaches such as privacy-preserving aggregation and synthetic data generation are emerging, the scarcity of high-quality, representative datasets remains a significant bottleneck for training reliable evacuation AI models [84].

**Standardization and Interoperability**: There is currently a lack of common standards for AI-based evacuation systems [17], [85]. Different research teams use different metrics (evacuation time, clearance rate, etc.), making direct comparison difficult [86]. More critically, in practical terms, one building’s AI evacuation system may not communicate with another’s, or integrate easily with city emergency networks, because no standard data formats or protocols exist [87]. The absence of interoperability standards means deploying a system in a new building often requires a custom solution, slowing adoption [87]. The community recognizes the need for agreed-upon benchmarks, data schemas, and communication interfaces for evacuation technology [88].

**Human Factor:** Studies show that compliance with AI-generated evacuation instructions can be quite limited; experimental work on robot-guided evacuation found that only about one-third of participants followed the automated guidance during test scenarios [89]. Research indicates that evacuation behavior and willingness to follow guidance vary across cultures and demographic contexts. For example, survey-based studies show differences in how people react to evacuation orders depending on national cultural norms or local social values [90]. Meanwhile, trust and compliance with AI-based evacuation guidance are strongly influenced by how reliable and transparent the system appears, as well as by users’ prior experience with similar technologies, rather than being uniformly high across all individuals [91], [92]. Studies examining AI-supported emergency response consistently highlight ethical concerns and algorithmic bias as major barriers to adoption, reinforcing the need to address human factors in evacuation technologies [87].

**Regulatory and Liability Issues:** AI-based evacuation systems face regulatory uncertainty because current building and fire-safety regulations do not explicitly cover real-time, AI-driven route guidance [93]. Liability remains uncertain because current legal frameworks do not clearly assign responsibility when AI-driven safety recommendations contribute to harm, leaving developers, operators, and authorities exposed to ambiguity [83]. These regulatory and legal uncertainties can discourage organizations from adopting AI evacuation tools, since they worry about potential lawsuits or failing to meet existing safety requirements.

Bringing AI evacuation systems from promising prototypes to widespread use will require addressing several interconnected challenges. Technical barriers such as data limitations, missing standards, and insufficient validation matter just as much as socio-technical concerns like trust and legal frameworks. The field increasingly recognizes that technical performance alone is not enough; ethical, equitable, and well-governed approaches are essential to ensure these technologies are safe, trusted, and beneficial for all communities.

## V. FUTURE DIRECTION

The field of AI-driven emergency evacuation is rapidly advancing, with several emerging research frontiers

**Explainable AI (XAI):** There is increasing focus on developing evacuation planning AI that can interpret recommendations in a way that humans can easily understand [67]. In life-and-death scenarios, emergency managers need to understand why an AI directs people along a certain route (e.g. “Route B is recommended because Route A is congested”). Transparent, explainable logic builds user trust and accountability [94]. Future systems will let responders query the AI’s reasoning in real time. The challenge is delivering succinct, relevant explanations under crisis conditions and research is exploring interfaces that quickly convey an AI’s reasoning to both trained personnel and panicked civilians.

**Federated & Privacy-Preserving Learning:** To overcome data-sharing barriers, federated learning enables multiple buildings or agencies to train a common evacuation model without centralizing sensitive data [95], [96]. Each site updates the model locally on its drill logs or sensor data, and only aggregated updates are shared [97], [98]. This preserves privacy while allowing learning from a wider range of scenarios (improving the model’s robustness). Studies suggest such distributed training can generalize better across different building layouts and conditions [99], [100]. Ongoing research is tackling technical hurdles like heterogeneous data (e.g. varying building types) and securing the federated process [101], [102]. Techniques like differential privacy and encryption further ensure that even model updates don’t leak personal information, addressing legal and ethical concerns about occupant data [103].

**Multi-hazard & Climate Adaptation:** With climate change driving more frequent and complex disasters, there is a push for Artificial Intelligence based evacuation that handles multiple hazard types (fire, flood, earthquake, etc.)[104]. Future systems will integrate diverse predictive models (for example, forecasting hurricane storm surge or wildfire smoke spread) so that evacuation routes maximize safety not only from the immediate threat but also secondary risks (e.g. avoiding flood-prone roads during a wildfire evacuation). Emerging research on multi-hazard early warning systems is exploring AI that fuses meteorological and geospatial data for holistic impact forecasts [104]. Complex scenarios like large urban wildfires during heatwaves or hurricane evacuations amid a pandemic underscore the need for adaptive, climate-resilient evacuation planning. Over the next decade, we expect evacuation platforms to become part of broader urban resilience frameworks, optimizing response plans for whatever crisis arises.

**Quantum Computing & Optimization:** Although quantum computing remains in the experimental stage, it has the potential to revolutionize the way NP-hard optimization problems in evacuation routing are solved [105]. Large-scale evacuation planning (with thousands of people and constraints) can be computationally intractable for classical algorithms, which often yield suboptimal solutions under time pressure.

Quantum algorithms, or hybrid quantum-classical methods, might in the future find better routes much faster by evaluating many possibilities in parallel [105]. Early research is formulating evacuation routing as a quantum problem (e.g. using quantum annealers for route optimization) and exploring how to incorporate quantum solvers for the most complex sub-problems [106]. For now, practical quantum advantages remain several years away, as current quantum hardware is limited [107]. However, initial prototypes in related domains (like vehicle routing and logistics) show promise in improving solution speed or quality [108]. Continued research in this area could eventually yield near real-time optimization tools for evacuations, especially as more powerful quantum machines emerge.

**Multi-modal Information Fusion**: Next-generation evacuation platforms will strive for a holistic view of the emergency by fusing data from many sources: building sensors and alarms, wearables and smartphones of occupants, traffic cameras, transit systems, 911 call centers, social media feeds, and more [109]. By integrating multi-modal inputs, an AI can eliminate “blind spots” in situational awareness, for instance, if multiple people tweet about a blocked exit or a distress call comes from a specific room, the system can incorporate that unstructured information into its evacuation model. Research on multi-modal fusion is developing architectures to handle different data types and uncertainty levels in real time [110]. This is challenging because data streams arrive at different rates and reliabilities (compare a continuous sensor feed to sporadic human reports), and the AI must reconcile them and filter noise. Nevertheless, advances in sensor networks, natural language processing, and data fusion are making this possible. Studies show that integrating visual, audio, and text data can substantially improve disaster situation classification and situational awareness [110]. Multi-modal AI fusion will enable more comprehensive and timely evacuation guidance by leveraging all available information during a crisis.

Future AI-driven evacuation systems are becoming more transparent, privacy-aware, and adaptive, integrating real-time multi-source data to support faster, more reliable, and resilient emergency response.

## VI. Conclusion

Artificial intelligence and machine learning are increasingly shaping evacuation planning and management. Recent studies show that reinforcement learning can reduce the number of stranded evacuees, computer vision can enhance real-time monitoring, and adaptive routing can accelerate evacuations. However, most existing systems have only been tested in simulation, highlighting the need for real-world evaluation. Progress is also limited by the lack of shared benchmarks and standards, as well as unresolved concerns related to trust, transparency, fairness, and privacy in AI-guided decision making. Continued investment in explainable and human-aware AI, along with stronger collaboration between researchers and emergency management agencies, is essential to move these approaches from experimental tools to reliable components of public safety planning. Addressing these gaps will allow AI-driven evacuation systems to improve safety, flexibility, and efficiency in future disasters.

## VII. Practitioner implications

This review highlights practical considerations for agencies adopting AI-based evacuation systems. Machine learning and reinforcement learning can enhance evacuation performance through dynamic routing, congestion reduction, and adaptation to changing hazards. Supervised models support fast and interpretable estimates, while reinforcement learning is better suited for complex and uncertain conditions.

Effective deployment requires integration with existing traffic and emergency management systems, supported by reliable data, adequate computing infrastructure, and real-world testing through drills and pilot studies. Human behavior remains critical, as trust, clear communication, and compliance strongly influence outcomes. Transparent, explainable systems with human oversight, along with early attention to privacy and interoperability, are essential for responsible implementation.

## Acknowledgment

The authors thank Dr. T. Edwin Chow for his guidance and valuable feedback throughout the development of this manuscript. The authors also thank their peers for constructive comments and discussions that helped improve the clarity and organization of the paper.

## References

[1] Huibo Bi and E. Gelenbe, “Cloud enabled emergency navigation using faster-than-real-time simulation,” in *2015 IEEE International Conference on Pervasive Computing and Communication Workshops (PerCom Workshops)*, IEEE, Mar. 2015, pp. 475–480. doi: 10.1109/PERCOMW.2015.7134084.

[2] A. Sagun, C. J. Anumba, and D. Bouchlaghem, “Safety Issues in Building Design to Cope with Extreme Events: Case Study of an Evacuation Process,” *J. Archit. Eng.*, vol. 20, no. 3, Sep. 2014, doi: 10.1061/(ASCE)AE.1943-5568.0000147.

[3] P. Huang, X. Lin, C. Liu, L. Fu, and L. Yu, “A real-time automatic fire emergency evacuation route selection model based on decision-making processes of pedestrians,” *Saf. Sci.*, vol. 169, p. 106332, Jan. 2024, doi: 10.1016/j.ssci.2023.106332.

[4] C. J. Van Westen, S. Ghosh, P. Jaiswal, T. R. Martha, and S. L. Kuriakose, “From landslide inventories to landslide risk assessment; an attempt to support methodological development in India,” in *the Second World Landslide Forum*, 2011, pp. 3–20. doi: 10.1007/978-3-642-31325-7-1.

[5] R. Zhu, B. Becerik-Gerber, J. Lin, and N. Li, “Behavioral, data-driven, agent-based evacuation simulation for building safety design using machine learning and discrete choice models,” *Adv. Eng. Informatics*, vol. 55, p. 101827, Jan. 2023, doi: 10.1016/j.aei.2022.101827.

[6] Y. Zhang, Z. Chai, and G. Lykotrafitis, “Deep reinforcement learning with a particle dynamics environment applied to emergency evacuation of a room with obstacles,” *Phys. A Stat. Mech. its Appl.*, vol. 571, p. 125845, Jun. 2021, doi:

10.1016/j.physa.2021.125845.

[7] M. Haghani, “Crowd dynamics research in the era of Covid-19 pandemic: Challenges and opportunities,” *Saf. Sci.*, vol. 153, p. 105818, Sep. 2022, doi: 10.1016/j.ssci.2022.105818.

[8] C. Hong, S. Park, K. Ju, and J. Lee, “An Open Disaster Information Platform, Methodology, and Visualization for High-Rise and Complex Facilities,” *Buildings*, vol. 14, no. 12, p. 4047, Dec. 2024, doi: 10.3390/buildings14124047.

[9] Y. Peng, S.-W. Li, and Z.-Z. Hu, “A self-learning dynamic path planning method for evacuation in large public buildings based on neural networks,” *Neurocomputing*, vol. 365, pp. 71–85, Nov. 2019, doi: 10.1016/j.neucom.2019.06.099.

[10] D. Zhang *et al.*, “Deep reinforcement learning and 3D physical environments applied to crowd evacuation in congested scenarios,” *Int. J. Digit. Earth*, vol. 16, no. 1, pp. 691–714, Oct. 2023, doi: 10.1080/17538947.2023.2182376.

[11] H. Nourkojouri, A. Nikkhah Dehnavi, S. Bahadori, and M. Tahsildoost, “Early design stage evaluation of architectural factors in fire emergency evacuation of the buildings using Pix2Pix and explainable XGBoost model,” *J. Build. Perform. Simul.*, vol. 16, no. 4, pp. 415–433, Jul. 2023, doi: 10.1080/19401493.2022.2163422.

[12] V. Wong and K. Law, “Fusion of CCTV Video and Spatial Information for Automated Crowd Congestion Monitoring in Public Urban Spaces,” *Algorithms*, vol. 16, no. 3, p. 154, Mar. 2023, doi: 10.3390/a16030154.

[13] E. Testa, R. C. Barros, and S. R. Musse, “CrowdEst: a method for estimating (and not simulating) crowd evacuation parameters in generic environments,” *Vis. Comput.*, vol. 35, no. 6–8, pp. 1119–1130, Jun. 2019, doi: 10.1007/s00371-019-01684-9.

[14] A. M. Ibrahim, I. Venkat, K. G. Subramanian, A. T. Khader, and P. De Wilde, “Intelligent Evacuation Management Systems,” *ACM Trans. Intell. Syst. Technol.*, vol. 7, no. 3, pp. 1–27, Apr. 2016, doi: 10.1145/2842630.

[15] F. Pu, Z. Li, Y. Wu, C. Ma, and R. Zhao, “Recent advances in disaster emergency response planning: Integrating optimization, machine learning, and simulation,” *Saf. Emerg. Sci.*, vol. 1, no. 1, p. 9590007, Mar. 2025, doi: 10.26599/SES.2025.9590007.

[16] A. C. Rosa, M. C. Falqueiro, R. Bonacin, F. L. L. de Mendonça, G. P. R. Filho, and V. P. Gonçalves, “EvacuAI: An Analysis of Escape Routes in Indoor Environments with the Aid of Reinforcement Learning,” *Sensors*, vol. 23, no. 21, p. 8892, Nov. 2023, doi: 10.3390/s23218892.

[17] R. Ternero *et al.*, “Artificial intelligence methodologies for building evacuation plan modeling,” *J. Build. Eng.*, vol. 96, p. 110408, Nov. 2024, doi: 10.1016/j.jobe.2024.110408.

[18] P. Berggold, S. Nousias, R. K. Dubey, and A. Borrmann, “Towards predicting Pedestrian Evacuation Time and Density from Floorplans using a Vision Transformer,” Jun. 2023, [Online]. Available: http://arxiv.org/abs/2306.15318

[19] A. Sahebi, K. Jahangiri, A. Alibabaei, and D. Khorasani-Zavareh, “Using Artificial Intelligence for Predicting the Duration of Emergency Evacuation During Hospital Fire,” *Disaster Med. Public Health Prep.*, vol. 17, p. e229, Oct. 2023, doi: 10.1017/dmp.2022.187.

[20] X. Zhou, H. Liu, F. Pourpanah, T. Zeng, and X. Wang, “A survey on epistemic (model) uncertainty in supervised learning: Recent advances and applications,” *Neurocomputing*, vol. 489, pp. 449–465, Jun. 2022, doi: 10.1016/j.neucom.2021.10.119.

[21] P. Linardatos, V. Papastefanopoulos, and S. Kotsiantis, “Explainable AI: A Review of Machine Learning Interpretability Methods,” *Entropy*, vol. 23, no. 1, p. 18, Dec. 2020, doi: 10.3390/e23010018.

[22] Z.-H. Zhou, “A brief introduction to weakly supervised learning,” *Natl. Sci. Rev.*, vol. 5, no. 1, pp. 44–53, Jan. 2018, doi: 10.1093/nsr/nwx106.

[23] J. Sharma, P.-A. Andersen, O.-C. Granmo, and M. Goodwin, “Deep Q-Learning With Q-Matrix Transfer Learning for Novel Fire Evacuation Environment,” *IEEE Trans. Syst. Man, Cybern. Syst.*, vol. 51, no. 12, pp. 7363–7381, Dec. 2021, doi: 10.1109/TSMC.2020.2967936.

[24] D. Xu, X. Huang, J. Mango, X. Li, and Z. Li, “Simulating multi-exit evacuation using deep reinforcement learning,” *Trans. GIS*, vol. 25, no. 3, pp. 1542–1564, Jun. 2021, doi: 10.1111/tgis.12738.

[25] R. Zhao *et al.*, “A Review of Abnormal Crowd Behavior Recognition Technology Based on Computer Vision,” *Appl. Sci.*, vol. 14, no. 21, p. 9758, Oct. 2024, doi: 10.3390/app14219758.

[26] A. N. Alhawsawi, S. D. Khan, and F. U. Rehman, “Deep learning framework for crowd congestion detection in smart cities via encoding motion irregularities using recurrence plots,” *J. King Saud Univ. Comput. Inf. Sci.*, vol. 37, no. 8, p. 258, Oct. 2025, doi: 10.1007/s44443-025-00294-x.

[27] K. Khan, W. Albattah, R. U. Khan, A. M. Qamar, and D. Nayab, “Advances and Trends in Real Time Visual Crowd Analysis,” *Sensors*, vol. 20, no. 18, p. 5073, Sep. 2020, doi: 10.3390/s20185073.

[28] V. K. Sharma, R. N. Mir, and C. Singh, “Scale-aware CNN for crowd density estimation and crowd behavior analysis,” *Comput. Electr. Eng.*, vol. 106, p. 108569, Mar. 2023, doi: 10.1016/j.compeleceng.2022.108569.

[29] M. R. Bhuiyan *et al.*, “A deep crowd density classification model for Hajj pilgrimage using fully convolutional neural network,” *PeerJ Comput. Sci.*, vol. 8, p. e895, Mar. 2022, doi: 10.7717/peerj-cs.895.

[30] M. A. Khan, H. Menouar, and R. Hamila, “LCDnet: a lightweight crowd density estimation model for real-time video surveillance,” *J. Real-Time Image Process.*, vol. 20, no. 2, p. 29, Apr. 2023, doi: 10.1007/s11554-023-01286-8.

[31] M. Choi, S.-J. Cho, and C. S. Hwang, “Relieving Bottlenecks during Evacuations Using IoT Devices

and Agent-Based Simulation,” *Sustainability*, vol. 13, no. 16, p. 9465, Aug. 2021, doi: 10.3390/su13169465.

[32] M. Simon, M. Küchhold, T. Senst, E. Bochinski, and T. Sikora, “Video-based Bottleneck Detection utilizing Lagrangian Dynamics in Crowded Scenes,” Aug. 2019, doi: https://doi.org/10.48550/arXiv.1908.07772.

[33] Ehimah Obuse, Noah Ayanbode, Emmanuel Cadet, Edima David Etim, and Iboro Akpan Essien, “Edge AI Solutions for Real-Time IoT Device Threat Monitoring,” *Int. J. Sci. Res. Comput. Sci. Eng. Inf. Technol.*, vol. 10, no. 3, pp. 996–1030, May 2024, doi: 10.32628/CSEIT25113576.

[34] M. H. Sharif, L. Jiao, and C. W. Omlin, “Deep crowd anomaly detection: state-of-the-art, challenges, and future research directions,” *Artif. Intell. Rev.*, vol. 58, no. 5, p. 139, Feb. 2025, doi: 10.1007/s10462-024-11092-8.

[35] L. Alzubaidi *et al.*, “Review of deep learning: concepts, CNN architectures, challenges, applications, future directions,” *J. Big Data*, vol. 8, no. 1, p. 53, Mar. 2021, doi: 10.1186/s40537-021-00444-8.

[36] B. Zhang, J. T. Lo, H. Fang, C. Xie, T. Tang, and S. Lo, “Coupled simulation-optimization model for pedestrian evacuation guidance planning,” *Simul. Model. Pract. Theory*, vol. 134, p. 102922, Jul. 2024, doi: 10.1016/j.simpat.2024.102922.

[37] K. Guo, L. Zhang, and M. Wu, “Simulation-based multi-objective optimization towards proactive evacuation planning at metro stations,” *Eng. Appl. Artif. Intell.*, vol. 120, p. 105858, Apr. 2023, doi: 10.1016/j.engappai.2023.105858.

[38] M. A. Lopez-Carmona and A. Paricio Garcia, “CellEVAC: An adaptive guidance system for crowd evacuation through behavioral optimization,” *Saf. Sci.*, vol. 139, p. 105215, Jul. 2021, doi: 10.1016/j.ssci.2021.105215.

[39] V.-Q. Nguyen, H.-T. Vu, V.-H. Nguyen, and K. Kim, “A Smart Evacuation Guidance System for Large Buildings,” *Electronics*, vol. 11, no. 18, p. 2938, Sep. 2022, doi: 10.3390/electronics11182938.

[40] Y. Xue, R. Wu, J. Liu, and X. Tang, “Crowd Evacuation Guidance Based on Combined Action Reinforcement Learning,” *Algorithms*, vol. 14, no. 1, p. 26, Jan. 2021, doi: 10.3390/a14010026.

[41] F. K. Alqahtani, M. Sherif, A. Ghanem, and M. Abdelhafeez, “Inclusive crowd evacuation modeling under heterogeneous mobility constraints,” *Sci. Rep.*, vol. 15, no. 1, p. 35337, Oct. 2025, doi: 10.1038/s41598-025-19403-x.

[42] M. Haghani and M. Sarvi, “Calibrating parameters of crowd evacuation simulation at strategic, tactical and operational levels: Which one matters most?,” Sep. 2021, [Online]. Available: http://arxiv.org/abs/2109.02885

[43] O. Niyomubyeyi, T. E. Sicuaio, J. I. Díaz González, P. Pilesjö, and A. Mansourian, “A Comparative Study of Four Metaheuristic Algorithms, AMOSA, MOABC, MSPSO, and NSGA-II for Evacuation Planning,” *Algorithms*, vol. 13, no. 1, p. 16, Jan. 2020, doi: 10.3390/a13010016.

[44] D. Łozowicka, “The design of the arrangement of evacuation routes on a passenger ship using the method of genetic algorithms,” *PLoS One*, vol. 16, no. 8, p. e0255993, Aug. 2021, doi: 10.1371/journal.pone.0255993.

[45] M. Goerigk, K. Deghdak, and P. Heßler, “A comprehensive evacuation planning model and genetic solution algorithm,” *Transp. Res. Part E Logist. Transp. Rev.*, vol. 71, pp. 82–97, Nov. 2014, doi: 10.1016/j.tre.2014.08.007.

[46] Y. Niu, J. Yu, D. Lu, R. Mu, and J. Wen, “Spatial Allocation Method of Evacuation Guiders in Urban Open Public Spaces: A Case Study of Binjiang Green Space in Xuhui District, Shanghai, China,” *Int. J. Environ. Res. Public Health*, vol. 19, no. 19, p. 12293, Sep. 2022, doi: 10.3390/ijerph191912293.

[47] Y. Shimura and K. Yamamoto, “Method of Searching for Earthquake Disaster Evacuation Routes Using Multi-Objective GA and GIS,” *J. Geogr. Inf. Syst.*, vol. 06, no. 05, pp. 492–525, 2014, doi: 10.4236/jgis.2014.65042.

[48] Y. Xiao-xia, Z. Rui, L. I. Yong-xing, and Q. U. Da-yi, “A multi-objective route optimization method for passenger evacuations at subway stations during a fire outbreak,” 交通运输工程学报, vol. 23, no. 5, pp. 192–209, 2023.

[49] X. Yang, R. Zhang, Y. Li, and F. Pan, “Passenger Evacuation Path Planning in Subway Station Under Multiple Fires Based on Multiobjective Robust Optimization,” *IEEE Trans. Intell. Transp. Syst.*, vol. 23, no. 11, pp. 21915–21931, Nov. 2022, doi: 10.1109/TITS.2022.3190291.

[50] C. Li, C. Jiang, J. Chen, M. Y. Lam, J. Xia, and R. Ahmadian, “An overview of flood evacuation planning: Models, methods, and future directions,” *J. Hydrol.*, vol. 656, p. 133026, Aug. 2025, doi: 10.1016/j.jhydrol.2025.133026.

[51] E. Pourrahmani, M. R. Delavar, and M. A. Mostafavi, “Optimization of an evacuation plan with uncertain demands using fuzzy credibility theory and genetic algorithm,” *Int. J. Disaster Risk Reduct.*, vol. 14, pp. 357–372, Dec. 2015, doi: 10.1016/j.ijdrr.2015.09.002.

[52] D. Xiao, J. Li, Z. Zhang, Z. Gu, Y. Fu, and J. Niu, “Optimization of personnel evacuation routes for sudden nuclear accidents based on hybrid genetic-grey wolf optimizer algorithm,” *Nucl. Eng. Technol.*, vol. 57, no. 3, p. 103223, Mar. 2025, doi: 10.1016/j.net.2024.09.026.

[53] C. D. Girotto *et al.*, “A critical review of digital technology innovations for early warning of water-related disease outbreaks associated with climatic hazards,” *Int. J. Disaster Risk Reduct.*, vol. 100, p. 104151, Jan. 2024, doi: 10.1016/j.ijdrr.2023.104151.

[54] M. Almatared, H. Liu, O. Abudayyeh, O. Hakim, and M. Sulaiman, “Digital-Twin-Based Fire Safety Management Framework for Smart Buildings,” *Buildings*, vol. 14, no. 1, p. 4, Dec. 2023, doi: 10.3390/buildings14010004.

[55] J. K. N. Tan, S. Zhang, A. W.-K. Law, and S. H. Cheung, “Digital-twin enabled evacuation to improve individual and community resilience of building occupants against indoor Fires: Framework and route-finding algorithm,” *Dev. Built Environ.*, vol. 22, p. 100672, Apr. 2025, doi: 10.1016/j.dibe.2025.100672.

[56] C. Dumitrescu, V. Radu, R. Gheorghe, A.-I. Tăbîrcă, M.-C. Ștefan, and L. Manea, “Crowd Panic Behavior Simulation Using Multi-Agent Modeling,” *Electronics*, vol. 13, no. 18, p. 3622, Sep. 2024, doi: 10.3390/electronics13183622.

[57] K. S. Ochoa and T. Comes, “A Machine learning approach for rapid disaster response based on multi-modal data. The case of housing & shelter needs,” Aug. 2021, [Online]. Available: http://arxiv.org/abs/2108.00887

[58] R. Cheng, L. Hou, and S. Xu, “A Review of Digital Twin Applications in Civil and Infrastructure Emergency Management,” *Buildings*, vol. 13, no. 5, p. 1143, Apr. 2023, doi: 10.3390/buildings13051143.

[59] Y. Sun, S.-K. Huang, and X. Zhao, “Predicting Hurricane Evacuation Decisions with Interpretable Machine Learning Methods,” *Int. J. Disaster Risk Sci.*, vol. 15, no. 1, pp. 134–148, Feb. 2024, doi: 10.1007/s13753-024-00541-1.

[60] G. Jang *et al.*, “Self- and semi-supervised learning for evacuation time modeling within fire emergencies in nuclear power plants,” *Process Saf. Environ. Prot.*, vol. 188, pp. 1256–1267, Aug. 2024, doi: 10.1016/j.psep.2024.05.145.

[61] Y. Yang *et al.*, “Multiagent Collaboration for Emergency Evacuation Using Reinforcement Learning for Transportation Systems,” *IEEE J. Miniaturization Air Sp. Syst.*, vol. 3, no. 4, pp. 232–241, Dec. 2022, doi: 10.1109/JMASS.2022.3210531.

[62] N. Viola, “A reinforcement learning approach to real-time emergency evacuation.” 2024.

[63] S. Huang, J. Ji, Y. Wang, W. Li, and Y. Zheng, “A machine vision-based method for crowd density estimation and evacuation simulation,” *Saf. Sci.*, vol. 167, p. 106285, Nov. 2023, doi: 10.1016/j.ssci.2023.106285.

[64] Y. Ding, X. Chen, Y. Zhang, and X. Huang, “Smart building evacuation by tracking multi-camera network and explainable Re-identification model,” *Eng. Appl. Artif. Intell.*, vol. 148, p. 110394, May 2025, doi: 10.1016/j.engappai.2025.110394.

[65] R. Ibrahim, M. Marzouk, and A. Bayoumi, “Help Me Evacuate! A Smart Adaptable Evacuation System With Congestion Prediction Capabilities,” *IEEE Access*, vol. 11, pp. 95697–95710, 2023, doi: 10.1109/ACCESS.2023.3312054.

[66] K. A. Islam, D. Q. Chen, M. Marathe, H. Mortveit, S. Swarup, and A. Vullikanti, “Simulation-Assisted Optimization for Large-Scale Evacuation Planning with Congestion-Dependent Delays,” in *Proceedings of the Thirty-Second International Joint Conference on Artificial Intelligence*, California: International Joint Conferences on Artificial Intelligence Organization, Aug. 2023, pp. 5359–5367. doi: 10.24963/ijcai.2023/595.

[67] A. Mohammadiounotikandi, H. F. Fakhruldeen, M. N. Meqdad, B. F. Ibrahim, N. Jafari Navimipour, and M. Unal, “A Fire Evacuation and Control System in Smart Buildings Based on the Internet of Things and a Hybrid Intelligent Algorithm,” *Fire*, vol. 6, no. 4, p. 171, Apr. 2023, doi: 10.3390/fire6040171.

[68] O. Hosseini, M. Maghrebi, and M. F. Maghrebi, “Determining optimum staged-evacuation schedule considering total evacuation time, congestion severity and fire threats,” *Saf. Sci.*, vol. 139, p. 105211, Jul. 2021, doi: 10.1016/j.ssci.2021.105211.

[69] J. Neto, A. J. Morais, R. Gonçalves, and A. L. Coelho, “Guiding Evacuees to Improve Fire Building Evacuation Efficiency: Hazard and Congestion Models to Support Decision Making by a Context-Aware Recommender System,” *Buildings*, vol. 13, no. 12, p. 3038, Dec. 2023, doi: 10.3390/buildings13123038.

[70] Z. Zhang, L. Tan, and R. L. K. Tiong, “Evacuation path optimization algorithm for grassland fires based on SAR imagery and intelligent optimization,” *Front. Environ. Sci.*, vol. 13, Mar. 2025, doi: 10.3389/fenvs.2025.1522933.

[71] Y. Geng *et al.*, “Deep Reinforcement Learning Based Dynamic Route Planning for Minimizing Travel Time,” in *2021 IEEE International Conference on Communications Workshops (ICC Workshops)*, IEEE, Jun. 2021, pp. 1–6. doi: 10.1109/ICCWorkshops50388.2021.9473555.

[72] D. Li *et al.*, “A reinforcement learning-based routing algorithm for large street networks,” *Int. J. Geogr. Inf. Sci.*, vol. 38, no. 2, pp. 183–215, Feb. 2024, doi: 10.1080/13658816.2023.2279975.

[73] J. Zhu, W. Li, H. Li, Q. Wu, and L. Zhang, “A novel swarm intelligence algorithm for the evacuation routing optimization problem,” *Comput. Complex.*, vol. 1, no. 1, p. 2, 2017.

[74] S. S. Maharajpet and A. V Hegde, “Intelligent Real-Time Crowd Density Estimation for Proactive Event Safety: A Machine Learning Approach,” *Recent Res. Rev. J.*, vol. 4, no. 2, pp. 264–280, Dec. 2025, doi: 10.36548/rrrj.2025.2.005.

[75] T. Chu, J. Wang, L. Codeca, and Z. Li, “Multi-Agent Deep Reinforcement Learning for Large-Scale Traffic Signal Control,” *IEEE Trans. Intell. Transp. Syst.*, vol. 21, no. 3, pp. 1086–1095, Mar. 2020, doi: 10.1109/TITS.2019.2901791.

[76] Y. Zhou, Y. Yang, D. Liu, Y. Liu, S. Namilae, and H. Song, “Real-time Deep Reinforcement Learning for Evacuation under Emergencies,” 2024.

[77] Z. Feng, V. A. González, R. Amor, R. Lovreglio, and G. Cabrera-Guerrero, “Immersive virtual reality serious games for evacuation training and research: A systematic literature review,” *Comput. Educ.*, vol. 127, pp. 252–266, Dec. 2018, doi: 10.1016/j.compedu.2018.09.002.

[78] N. Kaur and H. Kaur, “A Multi-agent Based Evacuation Planning for Disaster Management: A Narrative Review,” *Arch. Comput. Methods Eng.*, vol.

29, no. 6, pp. 4085–4113, Oct. 2022, doi: 10.1007/s11831-022-09729-4.

[79] L. Myllyaho, M. Raatikainen, T. Männistö, T. Mikkonen, and J. K. Nurminen, “Systematic literature review of validation methods for AI systems,” *J. Syst. Softw.*, vol. 181, p. 111050, Nov. 2021, doi: 10.1016/j.jss.2021.111050.

[80] S. Afroogh, A. Akbari, E. Malone, M. Kargar, and H. Alambeigi, “Trust in AI: progress, challenges, and future directions,” *Humanit. Soc. Sci. Commun.*, vol. 11, no. 1, p. 1568, Nov. 2024, doi: 10.1057/s41599-024-04044-8.

[81] Y. Sun, X. Zhao, R. Lovreglio, and E. Kuligowski, “AI for large-scale evacuation modeling: promises and challenges,” in *Interpretable Machine Learning for the Analysis, Design, Assessment, and Informed Decision Making for Civil Infrastructure*, Elsevier, 2024, pp. 185–204. doi: 10.1016/B978-0-12-824073-1.00014-9.

[82] G. Camps-Valls *et al.*, “AI for Extreme Event Modeling and Understanding: Methodologies and Challenges,” Jun. 2024, [Online]. Available: http://arxiv.org/abs/2406.20080

[83] E. Veltmeijer and C. Gerritsen, “Legal and ethical implications of AI-based crowd analysis: the AI Act and beyond,” *AI Ethics*, vol. 5, no. 3, pp. 3173–3183, Jun. 2025, doi: 10.1007/s43681-024-00644-x.

[84] J. M. Mendes, A. Barbar, and M. Refaie, “Synthetic data generation: a privacy-preserving approach to accelerate rare disease research,” *Front. Digit. Heal.*, vol. 7, Mar. 2025, doi: 10.3389/fdgth.2025.1563991.

[85] J. Visave, “Transparency in AI for emergency management: building trust and accountability,” *AI Ethics*, vol. 5, no. 4, pp. 3967–3980, Aug. 2025, doi: 10.1007/s43681-025-00692-x.

[86] V. Viswanathan, C. E. Lee, M. H. Lees, S. A. Cheong, and P. M. A. Sloot, “Quantitative comparison between crowd models for evacuation planning and evaluation,” *Eur. Phys. J. B*, vol. 87, no. 2, p. 27, Feb. 2014, doi: 10.1140/epjb/e2014-40699-x.

[87] A. Bajwa, “AI-based Emergency Response Systems: A Systematic Literature Review on Smart Infrastructure Safety,” *SSRN Electron. J.*, 2025, doi: 10.2139/ssrn.5171521.

[88] C. A. Iglesias, A. Favenza, and Á. Carrera, “A Big Data Reference Architecture for Emergency Management,” *Information*, vol. 11, no. 12, p. 569, Dec. 2020, doi: 10.3390/info11120569.

[89] P. Robinette and A. M. Howard, “Trust in emergency evacuation robots,” in *2012 IEEE International Symposium on Safety, Security, and Rescue Robotics (SSRR)*, IEEE, Nov. 2012, pp. 1–6. doi: 10.1109/SSRR.2012.6523903.

[90] C. N. Van der Wal, E. Kinkel, E. R. I. Van Damme, E. R. Galea, M. Minkov, and F. M. T. Brazier, “The Effect of National Culture on Evacuation Response Behaviour: A Cross-Cultural Survey,” *Collect. Dyn.*, vol. 9, pp. 1–17, Jun. 2024, doi: 10.17815/CD.2024.154.

[91] K. A. Hoff and M. Bashir, “Trust in Automation,” *Hum. Factors J. Hum. Factors Ergon. Soc.*, vol. 57, no. 3, pp. 407–434, May 2015, doi: 10.1177/0018720814547570.

[92] E. Glikson and A. W. Woolley, “Human Trust in Artificial Intelligence: Review of Empirical Research,” *Acad. Manag. Ann.*, vol. 14, no. 2, pp. 627–660, Jul. 2020, doi: 10.5465/annals.2018.0057.

[93] X. Huang, X. Wu, and A. Usmani, “Perspectives of Using Artificial Intelligence in Building Fire Safety,” in *Handbook of Cognitive and Autonomous Systems for Fire Resilient Infrastructures*, Cham: Springer International Publishing, 2022, pp. 139–159. doi: 10.1007/978-3-030-98685-8_6.

[94] J. G. Dcruz, A. Zolotas, N. R. Greenwood, and M. Arana-Catania, “Structured AI Decision-Making in Disaster Management,” Sep. 2025, [Online]. Available: http://arxiv.org/abs/2509.01576

[95] Z. Belfeki, M. Krichen, M. Bouazizi, and S. Zidi, “Federated learning for natural disaster management: challenges, opportunities, and future directions,” *Cluster Comput.*, vol. 28, no. 10, p. 650, Oct. 2025, doi: 10.1007/s10586-025-05353-6.

[96] M. A. Gambito, L. Carnevale, M. R. Jabbarpour, B. Javadi, and M. Villari, “Hierarchical Federated Learning for Natural Disaster Management,” in *2024 IEEE/ACM 17th International Conference on Utility and Cloud Computing (UCC)*, IEEE, Dec. 2024, pp. 282–289. doi: 10.1109/UCC63386.2024.00047.

[97] Y. Jiang, “Intelligent Building Construction Management Based on BIM Digital Twin,” *Comput. Intell. Neurosci.*, vol. 2021, no. 1, Jan. 2021, doi: 10.1155/2021/4979249.

[98] B. Xiao and S.-C. Kang, “Development of an Image Data Set of Construction Machines for Deep Learning Object Detection,” *J. Comput. Civ. Eng.*, vol. 35, no. 2, Mar. 2021, doi: 10.1061/(ASCE)CP.1943-5487.0000945.

[99] W. Dai *et al.*, “Improving Generalization in Federated Learning with Model-Data Mutual Information Regularization: A Posterior Inference Approach,” in *Advances in Neural Information Processing Systems 37*, San Diego, California, USA: Neural Information Processing Systems Foundation, Inc. (NeurIPS), 2024, pp. 136646–136678. doi: 10.52202/079017-4341.

[100] L. Zhang, X. Lei, Y. Shi, H. Huang, and C. Chen, “Federated Learning with Domain Generalization,” Jan. 2023, [Online]. Available: http://arxiv.org/abs/2111.10487

[101] N. Saeed, M. Ashour, and M. Mashaly, “Comprehensive review of federated learning challenges: a data preparation viewpoint,” *J. Big Data*, vol. 12, no. 1, p. 153, Jun. 2025, doi: 10.1186/s40537-025-01195-6.

[102] L. Ge, H. Li, X. Wang, and Z. Wang, “A review of secure federated learning: Privacy leakage threats, protection technologies, challenges and future directions,” *Neurocomputing*, vol. 561, p. 126897, Dec. 2023, doi: 10.1016/j.neucom.2023.126897.

[103] N. Saber Rashid and H. Maseeh Yasin, “Privacy-preserving machine learning: a review of federated

learning techniques and applications,” *Int. J. Sci. World*, vol. 11, no. 1, pp. 30–39, Feb. 2025, doi: 10.14419/af03y111.

[104] M. Reichstein *et al.*, “Early warning of complex climate risk with integrated artificial intelligence,” *Nat. Commun.*, vol. 16, no. 1, p. 2564, Mar. 2025, doi: 10.1038/s41467-025-57640-w.

[105] C. D. B. Bentley, S. Marsh, A. R. R. Carvalho, P. Kilby, and M. J. Biercuk, “Quantum computing for transport optimization,” Jun. 2022, [Online]. Available: http://arxiv.org/abs/2206.07313

[106] E. Osaba, E. Villar-Rodriguez, P. Miranda-Rodriguez, and A. Asla, “Optimizing Package Delivery with Quantum Annealers: Addressing Time-Windows and Simultaneous Pickup and Delivery,” Apr. 2025, [Online]. Available: http://arxiv.org/abs/2504.01560

[107] Q. A. Memon, M. Al Ahmad, and M. Pecht, “Quantum Computing: Navigating the Future of Computation, Challenges, and Technological Breakthroughs,” *Quantum Reports*, vol. 6, no. 4, pp. 627–663, Nov. 2024, doi: 10.3390/quantum6040039.

[108] C. Onah and K. Michielsen, “Requirements for Early Quantum Advantage and Quantum Utility in the Capacitated Vehicle Routing Problem,” Sep. 2025, [Online]. Available: http://arxiv.org/abs/2509.11469

[109] D. Cicek and B. Kantarci, “Use of Mobile Crowdsensing in Disaster Management: A Systematic Review, Challenges, and Open Issues,” *Sensors*, vol. 23, no. 3, p. 1699, Feb. 2023, doi: 10.3390/s23031699.

[110] E. A. Domfeh and C. L. Dancy, “Human-AI Use Patterns for Decision-Making in Disaster Scenarios: A Systematic Review,” Sep. 2025, [Online]. Available: http://arxiv.org/abs/2509.12034

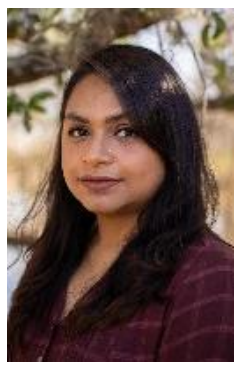

**Fahmina Binte Ibrahim** is pursuing her Ph.D. degree in Geographic Information Science at Texas State University, San Marcos, TX, USA. She completed the M.S. degree in Disaster Science and Management from the University of Dhaka, Dhaka, Bangladesh, in 2020. Her major field of study is geographic information science.

Her research and professional experience include GIS-based transportation and evacuation modeling, flood risk and hazard analysis, spatial data science, remote sensing, and machine learning applications for urban and environmental systems. She has authored and coauthored peer-reviewed journal articles and conference papers.

Ms. Ibrahim is a member of the American Geophysical Union and the American Association of Geographers. She is a recipient of the National Science and Technology Fellowship of Bangladesh and has received multiple academic and research awards.

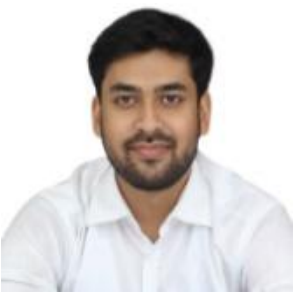

**Tanzim Hayat** is serving as an Assistant Professor in the Department of Disaster Science and Climate Resilience at the University of Dhaka, Bangladesh. Having completed both his Undergraduate and Master’s degrees in the same subject, his passion for teaching and research led to a career in academia. His research endeavors overlap with risk management and sustainable development, with a particular focus on applications of remote sensing and earth observation techniques.

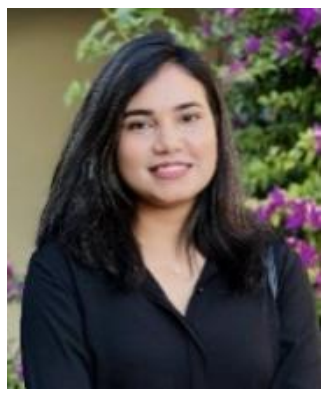

**Sadia Islam Ritu** is pursuing her Ph.D. in geographic information science (GIS) at Texas State University, TX, USA. She earned an M.Sc. in geography with GIS specialization from South Dakota State University, Brookings, SD, USA, in 2023, and an M.Sc. in physical geography from the University of Dhaka, Dhaka, Bangladesh, in 2020. Her major field of study is geographic information science.

She is currently a Graduate Research Assistant and Graduate Instructional Assistant at Texas State University, San Marcos, TX, USA. She has held research, teaching, and professional roles at South Dakota State University and in industry. Her work includes remote sensing, machine learning-based modeling, urban heat island analysis, and invasive species mapping. She has published in peer-reviewed journals. She has also served as reviewer for peer reviewed journals. Her research interests include environmental ecology, invasive species, land change science, remote sensing, and GIS, and the urban heat island.

Ms. Ritu is a member of the American Geophysical Union, the American Association of Geographers, and Phi Kappa Phi. She is the recipient of EROS (USGS) for her academic excellence and has received multiple academic and research awards.